\documentclass[10pt,twocolumn,letterpaper]{article}
\PassOptionsToPackage{table,x11names}{xcolor}
\usepackage[pagenumbers]{cvpr}
\def\confName{CVPR}
\def\confYear{2027}
\usepackage[utf8]{inputenc}
\usepackage[T1]{fontenc}
\usepackage{url}
\usepackage{booktabs}
\usepackage{amsfonts}
\usepackage{amsmath}
\usepackage{nicefrac}
\usepackage{microtype}
\usepackage{graphicx}
\usepackage{enumitem}
\usepackage{multirow,tabularx}
\usepackage{subcaption}
\usepackage{placeins}
\usepackage{wrapfig}
\usepackage{float}
\usepackage{amssymb}

\definecolor{cvprblue}{rgb}{0.21,0.49,0.74}
\usepackage[pagebackref,breaklinks,colorlinks,allcolors=cvprblue]{hyperref}

\newcommand{\ourwork}{ProtoCDisco}

\newlength{\paperheadingskip}
\newcommand{\paperheading}[1]{\par\addvspace{\paperheadingskip}\noindent\textbf{#1}\space\ignorespaces}

\title{\ourwork: Unsupervised Concept Discovery using Foundation Model Representations}

\author{
  Zhicheng Guo \quad Maximillian Machado \quad Jon Donnelly \quad Cynthia Rudin \\
  Duke University \\
  {\small\texttt{zhicheng.guo@duke.edu}, \texttt{maximillian.machado@duke.edu}} \\
  {\small\texttt{jon.donnelly@duke.edu}, \texttt{cynthia@cs.duke.edu}}
}

\AddToShipoutPicture{
  \AtPageLowerLeft{
    \put(\LenToUnit{0.5\paperwidth},\LenToUnit{0.25in}){
      \makebox(0,0){\normalfont\footnotesize \color{black}Preprint}
    }
  }
}

\begin{document}

\maketitle

\begin{abstract}

Visual concept discovery aims to identify recurring visual patterns in data, providing a structured vocabulary for describing visual content. However, in learned representations, concepts are not explicitly defined: they remain hidden within high-dimensional features, without clear structure.
Existing approaches attempt to uncover such concepts through post-hoc discovery methods, supervised prototype-based models, or clustering-based approaches, but typically struggle to simultaneously achieve spatial precision, unsupervised discovery, and semantic consistency across images.
We propose \ourwork, a framework that discovers visual concepts from foundation model representations without supervision. Our method learns a set of prototype anchors in a structured feature space, yielding precise concepts that are spatially coherent (consistently localized across images), distinct (minimally overlapping), and complete (preserving the backbone's discriminative power). Across diverse datasets and backbones, our concepts achieve competitive classification-probing performance while substantially improving coherence and distinctness. A 75-participant study evaluating 2,000 concepts on CUB-200 finds significantly higher ratings for semantic consistency, spatial focus, and interpretability for \ourwork{}, with greater inter-rater agreement than baselines.

\end{abstract}

\section{Introduction}

Visual concept discovery aims to identify recurring visual patterns in data, providing a structured vocabulary for describing visual content. Such concepts enable grounded comparisons across samples and reveal insights and patterns within a dataset. However, these concepts are not directly accessible from raw pixel space. Extracting them requires learned semantics. Modern vision models produce such representations and achieve strong performance across tasks, suggesting they could encode the rich semantics from raw inputs. Yet in these representations, concepts are not explicit: they remain entangled in high-dimensional space, making the encoded knowledge difficult to access or interpret.

To uncover concepts from learned representations, a growing body of work has explored post-hoc discovery and prototype-based approaches. Methods such as ACE, CRAFT, ICE, and MCD~\cite{ace, craft, ice, vielhaben2023multi} define concepts by clustering or factorizing intermediate features, but the resulting concepts are not spatially grounded -- a concept representing a wing tip should activate precisely on wing tips across images, not on scattered or inconsistent regions. End-to-end learned prototype-based models such as ProtoPNet and its variants~\cite{chen2019looks, moffett2026cosine, babbar2025different, donnelly2022deformable, donnelly2025rashomon} achieve this spatial localization, but require class labels and are coupled to supervised classification. Clustering raw features with k-means avoids the dependence on task labels but often produces spatially diffuse and semantically inconsistent groupings~\cite{hamilton2022unsupervised, huang2022segdiscovervisualconceptdiscovery}. Thus, existing methods typically address either spatial localization, task label dependence, or consistency across images, but not all three simultaneously.

In this work, we propose \ourwork, a framework for discovering spatially grounded concepts directly from pretrained vision representations without supervision. Our approach operates on a frozen backbone and learns a projected feature space in which patch-level features are assigned to a set of learned prototypes.
This enables the discovery of concepts that are spatially localized, clearly separated, and consistently expressed across images, while remaining independent of any specific prediction task.

This approach provides a principled way to organize pretrained representations into structured, interpretable concept representations.
Our primary contributions are as follows:
\begin{enumerate}
    \item \textbf{Unsupervised prototype learning without collapse.\footnote{By collapse, we mean a failure mode where most prototypes drift outside the patch distribution and become inactive, while all patches collapse onto the remaining few in a small region of latent space. See Section~\ref{sec:ablation} for empirical demonstration.}}
    We propose a prototype learning framework that operates on dense patch-level features of a frozen backbone without labeled supervision. Our objective enforces diversity and prevents collapse without requiring contrastive negatives, augmentation-based invariance, or classification-driven supervision.

    \item \textbf{Evaluation framework for unsupervised visual concepts.}

    We adapt existing supervised concept evaluation metrics to the unsupervised setting, evaluating discovered concepts along three axes: \textit{completeness} (preservation of discriminative information), \textit{coherence} (spatial consistency of activations across images), and \textit{distinctness} (separation between concepts). Our human study further supports the alignment of coherence and distinctness metrics with human judgments of concept quality.

    \item \textbf{Coherent concept discovery across domains and backbones.} We show that our method discovers spatially consistent and semantically meaningful concepts across four diverse datasets, achieving comparable or better downstream performance while producing substantially more coherent and distinct concepts than prior baselines. These advantages also generalize across four additional pretrained backbones on CUB-200.

\end{enumerate}

\begin{figure*}[!t]
    \centering

    \includegraphics[width=\linewidth]{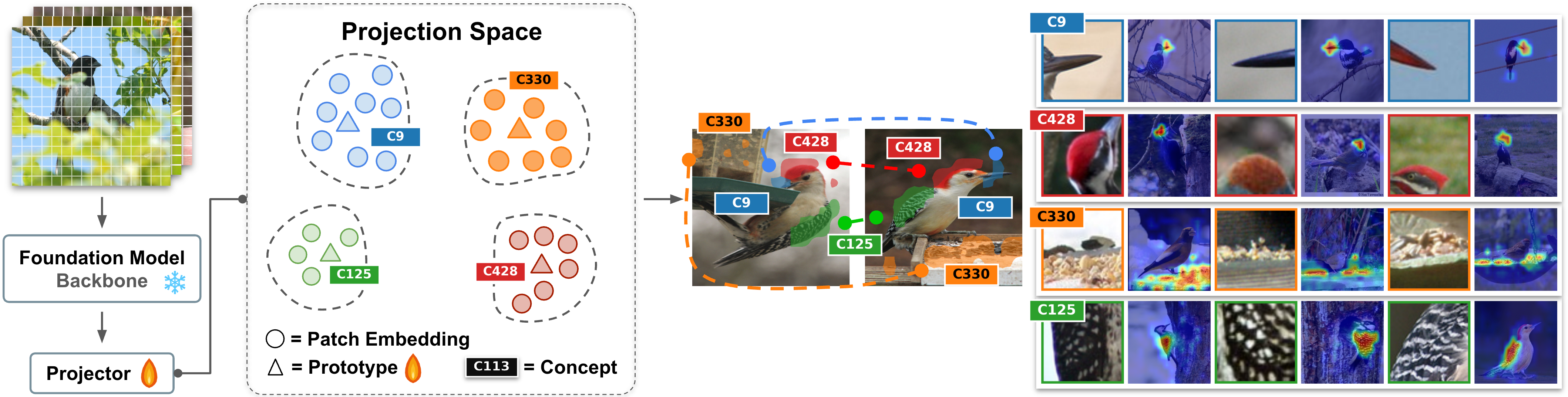}
    \caption{Overview of \ourwork. We project frozen patch embeddings into a learned space and train prototypes to form spatially coherent and mutually distinct concepts fully unsupervised. The learned projector organizes patch embeddings around prototype anchors, each of which defines a concept that localizes a recurring visual pattern across images. On this woodpecker example, the method identifies sharp beaks (C9), red crown plumage (C428), horizontal branches and ground surfaces (C330), and patterned feathers (C125).}
    \label{fig:main}
\end{figure*}

\section{Related Works}
\paperheading{Concept-based explanation and discovery.}
Concept-based explanation methods aim to identify interpretable factors that influence a model's predictions. TCAV~\cite{tcav} introduced concept activation vectors as directions in activation space corresponding to user-specified concepts. ACE~\cite{ace} automated concept discovery by segmenting images of a single predicted class into superpixels, clustering their activations, and scoring each cluster's importance for that class. ICE~\cite{ice} and CRAFT~\cite{craft} replaced clustering with non-negative matrix factorization of intermediate activations, with CRAFT additionally introducing recursive factorization across layers and concept attribution maps via implicit differentiation. MCD~\cite{vielhaben2023multi} generalized the concept definition to multi-dimensional linear subspaces obtained via sparse subspace clustering.

\looseness=-1
Recently sparse autoencoder approaches such as RA-SAE \cite{fel2025archetypal} have also been used to extract concepts from vision foundation model features, though SAE models assume an over-complete dictionary (number of concepts $\gg$ feature dimension) that differs from our evaluation and model setup. Separately, CoBalT~\cite{arefin2024unsupervised} uses self-supervised region representation learning and dictionary-based grouping to balance training samples for supervised robust classification. ExaM~\cite{heritier2025exam} discovers concepts via centroid assignment and combines self-supervised spatial constraints with supervised task objectives, encouraging concepts useful for the chosen prediction task.

\looseness=-1
In this work, we focus on discovering and evaluating spatially grounded concept vocabularies that reflect recurrent semantic structure in the dataset itself, rather than explaining a specific model's decisions or supporting a particular supervised task. Accordingly, several of the methods discussed above are outside our scope: TCAV requires user-specified annotations, ACE operates per predicted class via a trained classifier, CoBalT targets balanced supervised robust training, and ExaM incorporates task-specific supervision into concept learning. In this work, we adapt MCD, CRAFT, and $k$-means as closest baselines. We also compare against RA-SAE in Appendix~\ref{app:SAE}. Since its over-complete dictionary targets a different objective than dataset-level discovery with a fixed number of concepts, we treat it as a complementary reference rather than a direct baseline.

\paperheading{Prototype-based interpretable models.}
Prototype-based models provide interpretability by reasoning over learned prototypical parts. ProtoPNet~\cite{chen2019looks} introduced the paradigm of comparing image patches to class-specific prototypes for interpretable classification.
Unlike alternatives such as deep $k$-NN, prototype-based models are more stable to outliers and require comparison to a small fixed set of prototypes rather than the entire training set, making them faster and more interpretable at inference.
Subsequent work has extended this framework through architectural and training improvements~\cite{donnelly2022deformable, nauta2021neural, rymarczyk2022interpretable, rymarczyk2021protopshare, wang2023learning, ma2024looks, wang2021interpretable, nauta2021looks, rymarczyk2023icicle, nauta2023pip, willard2024looks}, and applied ProtoPNets to high-stakes domains~\cite{yang2024fpn, barnett2021case, choukali2024pseudo, wei2024mprotonet, barnett2024improving}. Recent work also explores non-parametric prototypes learned via clustering over pretrained features~\cite{zhu2025interpretable}.
These methods produce spatially grounded concepts by design but require class labels and optimize prototypes for a specific classification objective. The learned concepts thus only reflect features useful for distinguishing predefined classes for which labels exist. In contrast, our method operates without supervision, discovering prototypes from a frozen pretrained backbone and capturing patterns present in the data distribution itself rather than task-specific discriminative cues.

\paperheading{Unsupervised grouping and segmentation from pretrained representations.}
Recent work has shown that pretrained vision transformers produce patch tokens that act as strong semantic descriptors~\cite{caron2021emerging, simeoni2021localizing, wang2022self}, and contain rich spatial structure that can be grouped into semantically meaningful regions. Methods such as STEGO~\cite{hamilton2022unsupervised}, SegDiscover~\cite{huang2022segdiscovervisualconceptdiscovery}, and Leopart~\cite{ziegler2022self} cluster or refine dense features to produce part-level or semantic segmentations. PDiscoFormer~\cite{aniraj2024pdiscoformer} further improves part discovery using frozen DINOv2 representations, though it incorporates class-level supervision. The Segment Anything Model (SAM)~\cite{kirillov2023segment} produces class-agnostic segmentations from foundation models.

However, concept discovery and instance- or part-level segmentation are fundamentally different tasks, despite their appeared similarity. Concepts are not constrained by instance or part boundaries: they may be finer than a part, span across parts, or appear in background regions entirely outside any instance of interest (e.g., dotted textures, curvature shared across body parts, or contact surfaces such as a wooden pole rather than a sandy beach). A single spatial location may also participate in more than one concept simultaneously. In other words, previous methods are optimized for spatial partitioning, implicitly assuming that semantic parts are spatially distinct -- an assumption that doesn't hold for concepts.

Our goal, instead, is to learn a set of semantic concepts that consistently reappear across samples without this assumption.

\paperheading{Evaluating Concepts.}
Evaluating concept quality is an active area of research. Yeh et al.~\cite{yeh2020completeness} formalized completeness as the sufficiency of a concept set for predicting model behavior, and MCD~\cite{vielhaben2023multi} provides completeness guarantees for discovered subspaces via decomposition of the linear classifier weight vector. For prototype-based models, Huang et al.~\cite{huang2023evaluation} proposed consistency and stability metrics measuring whether prototypes correspond to the same part across images and under perturbation, while Zhu et al.~\cite{zhu2025interpretable} introduced distinctiveness and comprehensiveness scores measuring prototype overlap and foreground coverage.
These metrics primarily target supervised, class-specific settings. We adapt three axes -- completeness, coherence, and distinctness -- to the unsupervised, spatially grounded setting.
These respectively measure preservation of discriminative information (via probing of frozen concept activations), spatial consistency of activations, and overlap between concepts, enabling systematic comparison across methods.

\section{Methodology}
\subsection{Problem Setup and Architecture}
Given a dataset of images $\mathcal{X} = \{x_1, \dots, x_N\}$ and a frozen pretrained vision transformer $f$, our goal is to discover a set of $K$ visual concepts that organize the backbone's patch-level representations into interpretable, spatially grounded structures. No labels or annotations are required.
The backbone $f$ maps an image $x$ to a grid of patch tokens $f(x) \in \mathbb{R}^{C \times G \times G}$, where $G \times G$ is the patch grid resolution and $C$ is the backbone embedding dimension. These tokens are frozen throughout training \ourwork; no gradients flow through $f$.
Our model consists of two learnable components, illustrated in the left and center panels of Figure~\ref{fig:main}. First, a projection head $g_\theta: \mathbb{R}^C \to \mathbb{R}^D$, implemented as an MLP with LayerNorm and GELU activations, maps each patch token into a learned embedding space, producing a projected feature map $\mathbf{Z} \in \mathbb{R}^{D \times G \times G}$.

Second, a set of $K$ prototype vectors $\mathbf{P} = \{p_1, \dots, p_K\}$, with each $p_k \in \mathbb{R}^D$, serves as the concept anchors that patch embeddings cluster around in the projection space. From these, we derive a concept activation map $\mathbf{A} \in \mathbb{R}^{K \times G \times G}$ by computing the cosine similarity between the projected feature map $g(f(x))$ and the prototypes, followed by a ReLU. Each spatial location $(i,j)$ receives an activation value for every prototype, producing a dense concept map over the image.

\subsection{Training Objectives}
\label{sec:objectives}

The projection head and prototypes are jointly trained with a combination of objectives, each targeting a specific property of the discovered concepts. For notational convenience, we flatten the spatial dimensions of the feature maps when describing per-patch objectives: $\mathbf{b} \in \mathbb{R}^{N_p \times C}$ denotes the backbone tokens and $\mathbf{z} \in \mathbb{R}^{N_p \times D}$ the online projected tokens, where $N_p = G \times G$.

\paperheading{Neighborhood distillation.}
The projection head should map backbone features into a space that largely preserves local similarity structure from the backbone, while adapting to the concept-learning objectives. We encourage this via a student-teacher distillation loss over local neighborhoods.

The loss operates on (anchor, candidate) patch embedding pairs, where a candidate is any patch  from the training data other than the anchor itself. For each training step, we sample a set of anchor patches uniformly at random from all $B \cdot N_p$ patches in the batch, where $B$ is the batch size. For each anchor $i$, we construct a candidate set from two sources: \textbf{In-batch candidates} are all other patches in the current batch (excluding the anchor itself), projected through $g_\theta$ and carrying live gradients on both the anchor and candidate sides. \textbf{Memory bank candidates} are patches retrieved from a FIFO memory bank. For recent training steps, this memory bank stores each patch's backbone feature $\mathbf{b}$ together with its projection from an exponentially weighted moving average (EMA) copy of the projection head, $g_{\bar\theta}$, whose parameters are updated as $\bar\theta \leftarrow \alpha\bar\theta + (1-\alpha)\theta$ after each optimization step. The stored projections are detached, so bank candidates contribute to the student distribution with stable cached projections but do not provide gradients to model weights. Bank candidates are mined in backbone space using a stratified hard/semi-hard/tail sampler to maintain diversity.

For each (anchor, candidate) pair, we compute cosine similarities in both the backbone token space (using $\mathbf{b}$) and the projected space (using $\mathbf{z}$). Aggregating over all candidate patches for a given anchor yields a \emph{teacher} distribution from backbone similarities and a \emph{student} distribution from projected similarities, and we minimize the KL divergence between them. The teacher defines the neighborhood structure in the frozen backbone space; the student learns to preserve that structure in the projected space.

Concretely, for each anchor $i$ with candidate set of size $M$, we form similarity vectors $\mathbf{s}^b_i \in \mathbb{R}^M$ and $\mathbf{s}^z_i \in \mathbb{R}^M$ in backbone and projected space respectively, where $(\mathbf{s}^b_i)_j = \cos(\mathbf{b}_i, \mathbf{b}_j)$ and $(\mathbf{s}^z_i)_j = \cos(\mathbf{z}_i, \mathbf{z}_j)$. With $\tau_t$ and $\tau_s$ as teacher and student temperatures, we compute:
\begin{equation}
    \mathcal{L}_{\text{distill}} = \text{KL}\!\left(
        \text{softmax}\!\left(\frac{s^b_i}{\tau_t}\right)
        \;\Big\|\;
        \text{softmax}\!\left(\frac{s^z_i}{\tau_s}\right)
    \right)
\end{equation}

\paperheading{Symmetrical assignment.}
We would like the set of prototypes we learn to be both distinct from each other and fully capture all patch token information in a given dataset. We introduce two mutual information-based objectives to encourage this behavior.

Let $\mathbf{Q} \in \mathbb{R}^{M \times K}$ be the soft assignment matrix mapping patches to prototypes, where $M$ is the total number of patches and $K$ is the total number of prototypes, with $A_{n,k}$ the cosine activation between patch $n$ and prototype $k$ and $\tau$ a temperature hyperparameter. We define $Q^r_{n,k} = \exp(A_{n,k}/\tau) / \sum_{k'} \exp(A_{n,k'}/\tau)$ for the row direction and $Q^c_{n,k} = \exp(A_{n,k}/\tau) / \sum_{n'} \exp(A_{n',k}/\tau)$ for the column direction.

We apply a mutual information loss along both the rows and columns of $\mathbf{Q}$. In the row direction (patches $\Rightarrow$ prototypes), it encourages uniform prototype usage across the dataset while ensuring each patch commits to few prototypes. In the column direction (prototypes $\Rightarrow$ patches), it encourages uniform patch coverage across prototypes while ensuring each prototype activates selectively on a concentrated subset of patches. Formally, we define:
\begin{equation}
    \begin{aligned}
    \mathcal{L}_{\text{row}} &= -\left[H(\bar{Q}^r) - \frac{1}{M}\sum_n H(Q^r_{n,:})\right], \\
    \mathcal{L}_{\text{col}} &= -\left[H(\bar{Q}^c) - \frac{1}{K}\sum_k H(Q^c_{:,k})\right]
    \end{aligned}
\end{equation}
where $H(\cdot)$ denotes Shannon entropy, $\bar{Q}^r = \frac{1}{M}\sum_n Q^r_{n,:}$ is the prototype-usage distribution (a $K$-vector), and $\bar{Q}^c = \frac{1}{K}\sum_k Q^c_{:,k}$ is the patch-coverage distribution (an $M$-vector).
Minimizing these terms jointly maximizes the mutual information between patches and prototypes in both directions, preventing both prototype collapse (unused prototypes) and patch neglect (uncovered regions).

\paperheading{Attraction.}
We introduce two complementary attraction terms to anchor prototypes to specific spatial regions. The \textit{proto-to-sample} loss attracts each prototype toward its top-$k$ most activated patches; the \textit{sample-to-proto} loss attracts each patch toward its closest prototype while pushing it away from the rest:
\begin{equation}
\begin{aligned}
\mathcal{L}_{\text{p2s}} &= -\frac{1}{K}\sum_{p=1}^{K} \frac{1}{k}\sum_{j \in \text{top-}k(A_p)} A_{p,j}, \\
\mathcal{L}_{\text{s2p}} &= -\frac{1}{M}\sum_{n=1}^{M} \left(\max_k A_{n,k} - \frac{1}{K-1}\sum_{k' \neq k} A_{n,k'}\right).
\end{aligned}
\end{equation}
where $\text{top-}k(A_p)$ denotes the indices of the $k$ spatial locations with the highest activation for prototype $p$. In $\mathcal{L}_{\text{p2s}}$, gradients flow through the prototype vectors only (the feature map is detached); in $\mathcal{L}_{\text{s2p}}$, they flow through the projected feature map only (prototypes are detached). Here, compared to the assignment objectives that shape the global concept space via softmax-normalized distributions, the attraction terms act on our cosine similarities, grouping patch and prototype embeddings tightly around each other.

\paperheading{Recovery.}
To encourage the concept vocabulary to collectively retain the backbone's information, we add a cosine reconstruction term. For each patch $n$, let $\alpha_n = \mathrm{softmax}(A_n / \tau_r) \in \mathbb{R}^K$ be a soft assignment distribution over prototypes (with its own temperature $\tau_r$), and let $\hat{b}_n = W_r \sum_k \alpha_{n,k}\, p_k$ be the reconstruction obtained by mixing prototype vectors with $\alpha_n$ and mapping back to backbone space via a learned linear $W_r \in \mathbb{R}^{C \times D}$. The recovery loss is the mean cosine distance, $\mathcal{L}_{\text{rec}} = 1 - \frac{1}{M}\sum_{n=1}^{M} \langle \hat{b}_n, b_n \rangle / (\|\hat{b}_n\| \|b_n\|)$.

\paperheading{Uninformative concentration (optional).}
On datasets where a large proportion of patches correspond to uninformative regions (e.g., bland textures, empty sky, etc), the uniform usage constraint of the assignment loss can over-allocate prototypes to less informative regions. To address this, we pre-compute a per-patch informativeness score using a frozen ImageNet-pretrained ResNet50. For each image, we extract the feature map from the final convolutional layer and compute the $\ell_2$ norm as informativeness scores across channels at each spatial location. The intuition is that semantically rich regions produce higher-magnitude feature responses, while uniform texture and less complex regions produce lower-magnitude activations. As such, we encourage the model to adaptively allocate prototypes, limiting prototypes for low-magnitude patches.

Given prototype activations $\mathbf{A}$ and per-patch informativeness scores $\mathbf{v} \in \mathbb{R}^M$, we define a weight for each patch as $w_n = \text{ReLU}(\hat{v} - v_n)$, where $\hat{v} = \text{quantile}(\mathbf{v}, q)$ is the $q$-quantile of $\mathbf{v}$ and $q \in [0, 1]$ is a hyperparameter controlling the informativeness threshold. Patches with informativeness scores above the threshold receive zero weight; patches below receive weight proportional to how far below they fall. Using the row-normalized soft assignments $\mathbf{Q}^r$, we define a weighted prototype-usage marginal $\bar{Q}^{\text{low}} \in \mathbb{R}^K$ over information-poor patches and take its entropy as the concentration loss:
\begin{equation}
    \bar{Q}^{\text{low}}_k = \frac{\sum_n w_n \, Q^r_{n,k}}{\sum_n w_n}, \qquad
    \mathcal{L}_{\text{conc}} = -\sum_{k=1}^{K} \bar{Q}^{\text{low}}_k \log \bar{Q}^{\text{low}}_k.
\end{equation}
Minimizing this entropy encourages information-poor patches to concentrate their assignment mass onto a small number of prototypes, freeing up the prototype budget for information-rich regions.

\paperheading{Overall objective.}
The total training loss is a weighted combination:
\begin{equation}
    \begin{aligned}
    \mathcal{L} ={}& \lambda_d \mathcal{L}_{\text{distill}} + \lambda_a (\mathcal{L}_{\text{row}} + \mathcal{L}_{\text{col}}) \\
    &+ \lambda_{\text{att}} (\mathcal{L}_{\text{p2s}} + \mathcal{L}_{\text{s2p}}) + \lambda_r \mathcal{L}_{\text{rec}} + \lambda_c \mathcal{L}_{\text{conc}}
    \end{aligned}
\end{equation}
Each term addresses a specific axis of concept quality: distillation preserves backbone structure, assignment shapes prototype usage, attraction grounds prototypes spatially, recovery encourages information retention, and concentration prevents over-allocation of prototypes to information-poor regions. Ablation studies (Section~\ref{sec:ablation}) analyze the contribution of each component.

\begin{table*}[t]
\caption{Main results across four datasets, evaluated on test splits (mean $\pm$ std over 5 seeds). Our method achieves the best concept coherence and distinctness on every dataset and matches or approaches the backbone reference on completeness. Best per dataset is \textbf{bolded}, excluding backbone references (\textit{CLS} and \textit{Backbone}, shown in italics).}
\label{tab:main_results}
\centering
\footnotesize
\setlength{\tabcolsep}{3pt}
\renewcommand{\arraystretch}{0.9}
\setlength{\aboverulesep}{0.3ex}
\setlength{\belowrulesep}{0.3ex}
\begin{tabular*}{0.98\textwidth}{@{\extracolsep{\fill}}llcccc@{}}
\toprule
Metric & Method & CUB-200 & Aircraft & RESISC-45 & ADE20K \\
\midrule
Completeness $\uparrow$ (linear) & Ours    & $\mathbf{0.832 \pm 0.007}$ & $\mathbf{0.685 \pm 0.009}$ & $0.893 \pm 0.004$ & $0.618 \pm 0.003$ \\
 & K-means                                  & $0.727 \pm 0.009$ & $0.567 \pm 0.007$ & $\mathbf{0.916 \pm 0.002}$ & $\mathbf{0.631 \pm 0.002}$ \\
 & CRAFT                                    & $0.719 \pm 0.024$ & $0.566 \pm 0.012$ & $0.915 \pm 0.000$ & $0.629 \pm 0.008$ \\
 & MCD-SSC                                  & $0.684 \pm 0.009$ & $0.508 \pm 0.012$ & $0.912 \pm 0.003$ & $0.619 \pm 0.005$ \\
 & CLS                                      & $\mathit{0.894}$ & $\mathit{0.765}$ & $\mathit{0.931}$ & $\mathit{0.699}$ \\
\hline
Completeness $\uparrow$ (spatial) & Ours   & $\mathbf{0.864 \pm 0.008}$ & $\mathbf{0.740 \pm 0.008}$ & $\mathbf{0.947 \pm 0.001}$ & $0.683 \pm 0.005$ \\
 & K-means                                  & $0.852 \pm 0.012$ & $0.658 \pm 0.013$ & $0.939 \pm 0.002$ & $0.682 \pm 0.004$ \\
 & CRAFT                                    & $0.843 \pm 0.011$ & $0.650 \pm 0.006$ & $0.939 \pm 0.004$ & $\mathbf{0.685 \pm 0.006}$ \\
 & MCD-SSC                                  & $0.789 \pm 0.026$ & $0.629 \pm 0.016$ & $0.940 \pm 0.002$ & $0.656 \pm 0.003$ \\
 & Backbone                                 & $\mathit{0.873 \pm 0.003}$ & $\mathit{0.783 \pm 0.000}$ & $\mathit{0.950 \pm 0.002}$ & $\mathit{0.682 \pm 0.003}$ \\
\hline
Coherence $\uparrow$ (exact) & Ours        & $\mathbf{0.882 \pm 0.005}$ & $\mathbf{0.891 \pm 0.002}$ & $\mathbf{0.739 \pm 0.006}$ & $\mathbf{0.738 \pm 0.003}$ \\
 & K-means                                  & $0.563 \pm 0.005$ & $0.658 \pm 0.002$ & $0.445 \pm 0.003$ & $0.534 \pm 0.005$ \\
 & CRAFT                                    & $0.482 \pm 0.006$ & $0.577 \pm 0.008$ & $0.379 \pm 0.006$ & $0.426 \pm 0.005$ \\
 & MCD-SSC                                  & $0.273 \pm 0.003$ & $0.366 \pm 0.006$ & $0.211 \pm 0.005$ & $0.252 \pm 0.004$ \\
\hline
Coherence $\downarrow$ (dist) & Ours       & $\mathbf{0.243 \pm 0.018}$ & $\mathbf{0.326 \pm 0.012}$ & $\mathbf{1.456 \pm 0.041}$ & $\mathbf{1.074 \pm 0.020}$ \\
 & K-means                                  & $2.069 \pm 0.023$ & $1.163 \pm 0.017$ & $3.086 \pm 0.024$ & $1.902 \pm 0.028$ \\
 & CRAFT                                    & $2.447 \pm 0.031$ & $1.533 \pm 0.043$ & $3.476 \pm 0.054$ & $2.511 \pm 0.049$ \\
 & MCD-SSC                                  & $4.115 \pm 0.049$ & $2.823 \pm 0.063$ & $4.843 \pm 0.033$ & $3.795 \pm 0.031$ \\
\hline
Distinctness $\downarrow$ & Ours           & $\mathbf{0.164 \pm 0.004}$ & $\mathbf{0.159 \pm 0.005}$ & $\mathbf{0.231 \pm 0.001}$ & $\mathbf{0.251 \pm 0.005}$ \\
 & K-means                                  & $0.375 \pm 0.003$ & $0.387 \pm 0.002$ & $0.469 \pm 0.003$ & $0.317 \pm 0.001$ \\
 & CRAFT                                    & $0.374 \pm 0.004$ & $0.387 \pm 0.002$ & $0.467 \pm 0.004$ & $0.307 \pm 0.003$ \\
 & MCD-SSC                                  & $0.440 \pm 0.008$ & $0.456 \pm 0.006$ & $0.433 \pm 0.008$ & $0.526 \pm 0.006$ \\
\bottomrule
\end{tabular*}

\end{table*}

\subsection{Evaluation Metrics}
\label{sec:metrics}
We evaluate concept vocabularies through three complementary proxies: retained discriminative information (completeness), cross-image localization consistency (coherence), and spatial overlap between concepts (distinctness). These metrics are interpreted jointly. Section~\ref{sec:human_evaluation} evaluates semantic consistency, spatial focus, and interpretability through human judgments and measures their association with the automatic metrics.

\paperheading{Coherence.}
Coherence measures whether each concept activates consistently in the same spatial region across images. For example, a ``bird beak'' prototype should fire on the beak in every bird image; correspondingly, if the concept is truly consistent, patches highly activated by this prototype should themselves match beaks in other images. We use this cross-image consistency as a quantitative measure of how well prototype anchors capture stable concepts.

Let $P_c$ denote the embedding of concept $c$, which produces an activation tensor $A_c \in \mathbb{R}^{M \times G \times G}$ over $M$ images, with $(i,j)$ indexing spatial locations and $m$ indexing images.

For an indexed set $\{v_\alpha\}$ and integer $K$, we write $\operatorname*{arg\,max}^{K}_{\alpha} v_\alpha$ for the set of $K$ indices with largest values. We collect:
$\mathcal{N}_c = \operatorname*{arg\,max}^{N}_{(m,i,j)} A_{c,m,i,j}$, the $N$ highest-activation patches across all images, and $\mathcal{S}_c = \operatorname*{arg\,max}^{S}_{m} \max_{i,j} A_{c,m,i,j}$, the $S$ images on which concept $c$ activates strongly somewhere.
Treating each patch in $\mathcal{N}_c$ as a pseudo-prototype (which should capture the same concept as $P_c$), we compute its activation map on each image in $\mathcal{S}_c$ (which should contain concept $c$), yielding $N \times S$ maps in total.
For each image, we compare each pseudo-prototype's peak activation location with that of the original concept prototype using Chebyshev distance.

For each pseudo-prototype $n \in \mathcal{N}_c$, we compute its mean distance and exact-match rate across the $S$ images, then average across the $N$ neighbors of the concept prototype to obtain per-concept scores. We report the mean exact-match rate and mean distance $\bar{d}$ across concepts; lower $\bar{d}$ and higher match rate is more coherent.

In this work we use $N=50$ and $S=64$, chosen so that each concept is evaluated on a sufficient set of confidently-activating images.

\paperheading{Distinctness} measures whether different concepts activate on different spatial regions. For each concept pair we compute a soft IoU between their activation tensors, treating activations as soft set memberships. We offset the IoU expected by random chance: if concept $k$ randomly activates on a fraction $\pi_k$ of cells (its mean activation across all cells in the evaluation set), two such concepts overlap on roughly $\pi_i \pi_j$ of cells, giving an expected IoU of $\pi_i \pi_j / (\pi_i + \pi_j - \pi_i \pi_j)$. We subtract this baseline, $\text{IoU}_{\text{corr}} = \max(\text{IoU}_{ij} - \pi_i \pi_j / (\pi_i + \pi_j - \pi_i \pi_j),\; 0)$, and report the mean off-diagonal corrected IoU; lower is more distinct.

\paperheading{Completeness} measures how much of the backbone's discriminative information is retained. We train a linear probe on max-pooled prototype activations $\max_{i,j} A_{k,i,j}$ to predict image-level labels, with a probe on the backbone CLS token as a backbone reference. We also evaluate a small spatial attention head (2-layer, 4-head) on the full $[K, G, G]$ activation map to preserve spatial information, with the same head on backbone patch tokens as a matched backbone reference.

\section{Experiments}
\label{sec:exps}
\subsection{Experimental Setup}

\looseness=-1
We use a frozen DINOv2 ViT-L/14~\cite{oquab2023dinov2} as the pretrained backbone for the main experiments across four datasets.

We evaluate on CUB-200-2011~\cite{WahCUB_200_2011}, FGVC-Aircraft~\cite{maji13fine-grained}, RESISC-45~\cite{cheng2017remote}, and ADE20K~\cite{zhou2017scene}, spanning fine-grained bird and aircraft classification, remote-sensing scene recognition, and general scene understanding respectively. All images resized to $224 \times 224$ pixels. The datasets contain 200, 100, 45, and 657 classes with standard train / val / test splits of 5{,}400 / 594 / 5{,}794, 3{,}334 / 3{,}333 / 3{,}333, 18{,}900 / 6{,}300 / 6{,}300, and 18{,}837 / 1{,}985 / $na$ images respectively (ADE20K has no public test split, we use the validation set for evaluation).
To evaluate backbone generalization, we additionally evaluate SigLIP2~\cite{tschannen2025siglip}, Perception Encoder (PE-1024)~\cite{bolya2026perception}, RADIO-L~\cite{heinrich2025radiov2}, and DINOv3 ViT-L/16~\cite{simeoni2025dinov3} on CUB-200. Additional backbone results are provided in Appendix~\ref{app:cross_backbones}.
We compare against three unsupervised concept-discovery baselines, all operating on the same frozen backbone features as our method: $k$-means clustering of patch embeddings, MCD~\cite{vielhaben2023multi}, and CRAFT~\cite{craft}. We adapted MCD and CRAFT to our setting by running their discovery step over patch embeddings pooled across the dataset, with the number of concepts matching across methods. We also include RA-SAE~\cite{fel2025archetypal} in Appendix~\ref{app:SAE}, evaluated both with matching concept counts setup and in its native over-complete regime. We report it separately because RA-SAE is designed for an over-complete regime ($K \gg C$) that does not fit our matched-$K$ protocol.

We select configurations on unlabeled validation images using the mean predictive $R^2$ across prototypes. Each prototype's score measures the fraction of variance in the backbone's global image embedding explained by leave-one-out linear regression on its max-pooled activation.

\subsection{Main Results}

Table~\ref{tab:main_results} presents results across all four datasets over 5 seeds, using $K=500$ concepts for each discovery method.

\paperheading{Learned concepts retain discriminative information.}
With spatial probing, our representation matches or exceeds the test accuracy of every baseline across three datasets, with large margins on the fine-grained tasks. With a linear probe, we significantly outperform every baseline on CUB-200 and FGVC-Aircraft, while K-means leads on RESISC-45 and ADE20K. Our method nearly matches the backbone reference on most datasets with spatial probing.

\paperheading{Learned concepts are substantially more coherent.}
As shown in the coherence rows, our method achieves consistently higher exact-match fractions and lower mean winner-cell distances than every baseline across all four datasets, indicating each concept focuses on a coherent spatial region rather than scattering. The effect is particularly visible on CUB-200 and FGVC-Aircraft, where baselines over-split similar background regions into different concepts, with diffuse activations; our concentration loss counteracts this by consolidating background onto fewer prototypes.

\paperheading{Learned concepts are substantially more distinct.}
Our method produces significantly lower overlaps compared to all baselines on every dataset, showing that the learned prototypes carve out non-overlapping spatial territories. This is a direct consequence of the symmetrical assignment loss, which prevents prototypes from collapsing onto the duplicate concepts; baselines, lacking any explicit separation mechanism, exhibit more overlap and produce concepts that are more difficult to distinguish from one another. The coherence and distinctness advantages also persist on RESISC-45 and ADE20K, where concentration guidance is disabled, supporting the effectiveness of the core framework across visual domains.

\begin{figure}[hpt]
    \centering
    \includegraphics[width=\columnwidth]{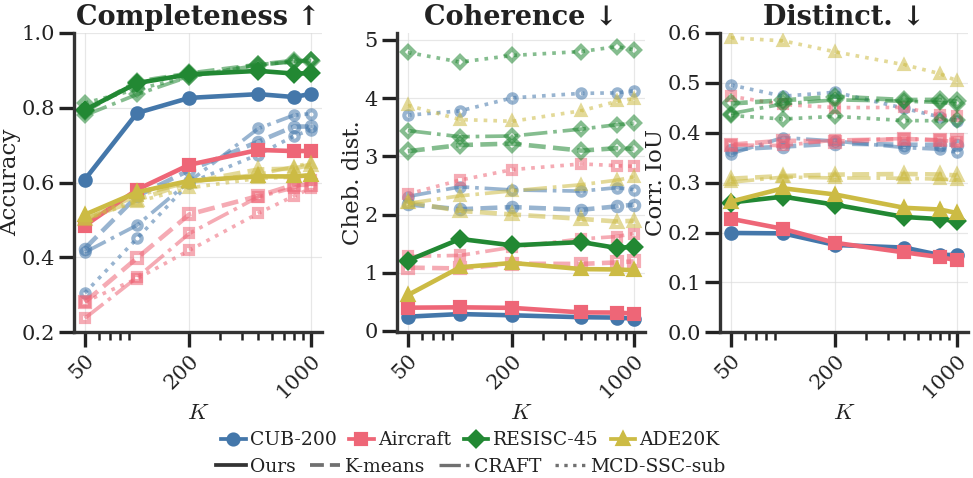}
    \caption{Evaluation metrics vs. concept vocabulary size $K$. Our method (solid) consistently outperforms baselines (dashed/dash-dot/dotted) in coherence and distinctness across $K$. On completeness (linear), baselines match our performance only on RESISC-45 and ADE20K.}
    \label{fig:scaling}
\end{figure}

\paperheading{Scaling with concept vocabulary size.}
\looseness=-1
Figure~\ref{fig:scaling} shows how completeness, coherence, and distinctness evolve as the number of concepts $K$ varies from 50 to 1000 for all methods. Completeness generally increases with $K$ across methods, as a larger vocabulary exposes finer distinctions to the probe. However, this trend could be misleading for baselines: the baselines' objectives have trivial high-capacity minimizers (nearest-neighbor classification, exact reconstruction, full feature-space coverage), so larger $K$ can improve probe accuracy without necessarily improving concept structure. For coherence, our method maintains a large advantage over baselines across all $K$. For distinctness, baseline methods stay flat or drift slightly worse with increasing $K$, plausibly due to crowding in the concept space leading to higher overlap, whereas our method shows a downward (improving) trend, suggesting that the symmetrical assignment loss continues to push prototypes apart even as the space becomes crowded. Across all $K$, our method maintains a substantial distinctness advantage over baselines.

\paperheading{Generalization across backbones.}
Table~\ref{tab:cross_backbones} shows that our method's advantages generalize across SigLIP2~\cite{tschannen2025siglip}, PE-1024~\cite{bolya2026perception}, RADIO-L~\cite{heinrich2025radiov2}, and DINOv3~\cite{simeoni2025dinov3}. Across all four backbones, \ourwork{} achieves the best coherence and distinctness scores, consistently outperforming baselines on concept quality while retaining competitive completeness. These results demonstrate that our approach discovers coherent and distinct concepts across diverse pretrained representations. Full results including RA-SAE are provided in Appendix~\ref{app:cross_backbones}.

\begin{table}[t]
\caption{Backbone robustness on CUB-200 with SigLIP2~\cite{tschannen2025siglip}, Perception Encoder (PE-1024)~\cite{bolya2026perception}, RADIO-L~\cite{heinrich2025radiov2}, and DINOv3~\cite{simeoni2025dinov3} ($K=500$). Test-set reporting and display conventions follow Table~\ref{tab:main_results}. $^{\dagger}$MCD-SSC collapses on PE-1024 (linear completeness $0.104$); its distinctness score is omitted.}
\label{tab:cross_backbones}
\centering
\footnotesize
\setlength{\tabcolsep}{0.5pt}
\setlength{\medmuskip}{1.5mu}
\renewcommand{\arraystretch}{0.9}
\setlength{\aboverulesep}{0.3ex}
\setlength{\belowrulesep}{0.3ex}
\begin{tabular*}{\columnwidth}{@{\extracolsep{\fill}}lcccc@{}}
\toprule
Method & SigLIP2 & PE-1024 & RADIO-L & DINOv3 \\
\midrule
\multicolumn{5}{@{}l}{\textit{Completeness $\uparrow$ (linear)}} \\
Ours & $0.785 \pm .010$ & $\mathbf{0.777 \pm .007}$ & $\mathbf{0.678 \pm .020}$ & $\mathbf{0.760 \pm .004}$ \\
K-means & $\mathbf{0.792 \pm .005}$ & $0.664 \pm .015$ & $0.559 \pm .015$ & $0.685 \pm .006$ \\
CRAFT & $0.784 \pm .010$ & $0.774 \pm .009$ & $0.558 \pm .004$ & $0.680 \pm .016$ \\
MCD-SSC & $0.578 \pm .014$ & $0.104 \pm .006$ & $0.560 \pm .016$ & $0.518 \pm .028$ \\
\textit{Global/CLS} & $\mathit{0.837 \pm .002}$ & $\mathit{0.729 \pm .001}$ & $\mathit{0.868 \pm .003}$ & $\mathit{0.911 \pm .001}$ \\
\midrule
\multicolumn{5}{@{}l}{\textit{Completeness $\uparrow$ (spatial)}} \\
Ours & $\mathbf{0.822 \pm .008}$ & $0.816 \pm .010$ & $0.761 \pm .008$ & $\mathbf{0.826 \pm .009}$ \\
K-means & $0.814 \pm .008$ & $0.727 \pm .020$ & $0.769 \pm .008$ & $0.807 \pm .012$ \\
CRAFT & $0.820 \pm .009$ & $0.823 \pm .009$ & $0.774 \pm .011$ & $0.825 \pm .011$ \\
MCD-SSC & $0.807 \pm .014$ & $\mathbf{0.826 \pm .015}$ & $\mathbf{0.787 \pm .015}$ & $0.796 \pm .010$ \\
\textit{Backbone} & $\mathit{0.869 \pm .007}$ & $\mathit{0.900 \pm .002}$ & $\mathit{0.864 \pm .010}$ & $\mathit{0.892 \pm .005}$ \\
\midrule
\multicolumn{5}{@{}l}{\textit{Coherence $\uparrow$ (exact)}} \\
Ours & $\mathbf{0.884 \pm .003}$ & $\mathbf{0.862 \pm .004}$ & $\mathbf{0.834 \pm .005}$ & $\mathbf{0.886 \pm .003}$ \\
K-means & $0.627 \pm .003$ & $0.517 \pm .001$ & $0.430 \pm .004$ & $0.443 \pm .002$ \\
CRAFT & $0.545 \pm .007$ & $0.349 \pm .002$ & $0.370 \pm .006$ & $0.380 \pm .009$ \\
MCD-SSC & $0.367 \pm .007$ & $0.290 \pm .006$ & $0.288 \pm .004$ & $0.234 \pm .005$ \\
\midrule
\multicolumn{5}{@{}l}{\textit{Coherence $\downarrow$ (dist)}} \\
Ours & $\mathbf{0.648 \pm .018}$ & $\mathbf{0.564 \pm .024}$ & $\mathbf{0.865 \pm .036}$ & $\mathbf{0.192 \pm .003}$ \\
K-means & $2.246 \pm .022$ & $4.191 \pm .065$ & $3.699 \pm .036$ & $1.408 \pm .010$ \\
CRAFT & $2.869 \pm .083$ & $5.429 \pm .071$ & $4.124 \pm .054$ & $1.759 \pm .029$ \\
MCD-SSC & $4.206 \pm .070$ & $7.799 \pm .099$ & $4.568 \pm .060$ & $4.095 \pm .072$ \\
\midrule
\multicolumn{5}{@{}l}{\textit{Distinctness $\downarrow$}} \\
Ours & $\mathbf{0.178 \pm .002}$ & $\mathbf{0.104 \pm .002}$ & $\mathbf{0.182 \pm .005}$ & $\mathbf{0.192 \pm .001}$ \\
K-means & $0.473 \pm .002$ & $0.301 \pm .002$ & $0.476 \pm .001$ & $0.396 \pm .003$ \\
CRAFT & $0.484 \pm .002$ & $0.392 \pm .003$ & $0.490 \pm .004$ & $0.408 \pm .003$ \\
MCD-SSC & $0.560 \pm .002$ & $\text{--}^{\dagger}$ & $0.526 \pm .003$ & $0.403 \pm .013$ \\
\bottomrule
\end{tabular*}

\end{table}

\subsection{Ablation Study}
\label{sec:ablation}

We evaluate the role of each loss component on CUB-200 validation set (Table~\ref{tab:ablation_loss}). The assignment loss is critical. Without it, the system collapses in two coupled ways: (1) most prototypes sit outside the region of the projected space where patch tokens actually live, leaving them inactive; (2) the remaining prototypes absorb most patch assignments, eliminating concept diversity and degrading the projected feature space. Without assignment, coherence scores improve despite severe losses in completeness and concept diversity, illustrating why the measures must be interpreted jointly.  The concentration loss has the largest impact on spatial coherence; without it, prototypes over-split on subtle background differences leading to coherence decrease. This is consistent with the finding that the concentration loss improves aggregate coherence primarily through prototype allocation, directing budget toward foreground regions, rather than by sharpening individual concept activations. In contrast, removing attraction primarily reduces spatial precision, indicating its role in grounding prototypes to neighborhood of patches. Distillation mainly affects completeness, consistent with its role in preserving backbone geometry. Finally, the recovery loss provides negligible benefit, suggesting that assignment and attraction already enforce sufficient prototype-to-patch alignment.

\begin{table}[hpt]
\caption{Ablation on CUB-200 validation set. Deltas vs.\ Full (\textcolor{green!60!black}{green}=better, \textcolor{red}{red}=worse). Proto.\,Alive: out of $K{=}500$.}
\label{tab:ablation_loss}
\centering
\setlength{\tabcolsep}{3pt}
\renewcommand{\arraystretch}{0.95}
\resizebox{\columnwidth}{!}{
\begin{tabular}{@{}lccccc@{}}
\toprule
 & Comp.$\uparrow$ & Coh.\,exact$\uparrow$ & Coh.\,dist$\downarrow$ & Distinct.$\downarrow$ & Proto.\,Alive \\
\midrule
Full          & 0.855 & 0.807 & 0.409 & 0.170 & 454 \\
\midrule
$\varnothing$\,distill.   & 0.796\,\textcolor{red}{-.059}    & 0.812\,\textcolor{green!60!black}{+.005} & 0.471\,\textcolor{red}{+.062}    & 0.108\,\textcolor{green!60!black}{-.061} & 500\,\textcolor{green!60!black}{+46}  \\
$\varnothing$\,assign.    & 0.189\,\textcolor{red}{-.667}    & 0.854\,\textcolor{green!60!black}{+.047} & 0.202\,\textcolor{green!60!black}{-.207} & 0.576\,\textcolor{red}{+.406}    & 130\,\textcolor{red}{-324} \\
$\varnothing$\,attract.   & 0.828\,\textcolor{red}{-.027}    & 0.768\,\textcolor{red}{-.040}    & 0.618\,\textcolor{red}{+.209}    & 0.136\,\textcolor{green!60!black}{-.033} & 486\,\textcolor{green!60!black}{+32}  \\
$\varnothing$\,recovery   & 0.854\,\textcolor{red}{-.002}    & 0.819\,\textcolor{green!60!black}{+.011} & 0.366\,\textcolor{green!60!black}{-.044} & 0.178\,\textcolor{red}{+.009}    & 454\,{+0}  \\
$\varnothing$\,concentr.  & 0.776\,\textcolor{red}{-.079}    & 0.730\,\textcolor{red}{-.077}    & 1.298\,\textcolor{red}{+.889}    & 0.239\,\textcolor{red}{+.070}    & 494\,\textcolor{green!60!black}{+40}  \\
\bottomrule
\end{tabular}
}

\end{table}

\FloatBarrier
\subsection{Human Evaluation}
\label{sec:human_evaluation}

\looseness=-1

We conducted a human study to evaluate the semantic consistency, spatial focus, and interpretability of the discovered concepts. Seventy-five participants evaluated 2,000 CUB-200 concepts, comprising 500 concepts each from \ourwork{}, K-means, CRAFT, and MCD-SSC. Each participant evaluated 80 concept cards. Each concept was evaluated by three independent raters, who assessed how semantically consistent its examples were, how spatially focused its activations were, and how interpretable the concept was. Each question offered five response options, scored from 1 to 5, with higher scores indicating better quality.

\paperheading{Our concepts achieve higher human ratings and agreement.}
\looseness=-1
Table~\ref{tab:human_evaluation} shows that \ourwork{} achieves the highest ratings on all three dimensions, exceeding the strongest baseline by 0.61 points in semantic consistency, 1.08 in spatial focus, and 0.73 in interpretability. Our concepts also elicit substantially higher inter-rater agreement: ratings fall within one point for 67.9\% of concept-question pairs, compared with 41.9--46.8\% for baselines. All method comparisons across mean ratings and both agreement measures remain significant after a global Holm correction ($p_{\mathrm{adj}}<0.0005$; Appendix~\ref{app:human_evaluation}).

\begin{table}[htp]
\caption{Human evaluation on CUB-200. Ratings use a five-point scale. Agreement is the percentage of concepts whose three ratings span at most one point, averaged across the three questions.}
\label{tab:human_evaluation}
\centering
\footnotesize
\setlength{\tabcolsep}{3pt}
\renewcommand{\arraystretch}{0.95}
\begin{tabular*}{\columnwidth}{@{\extracolsep{\fill}}lcccc@{}}
\toprule
Method & Semantic $\uparrow$ & Spatial $\uparrow$ & Interp. $\uparrow$ & Agreement $\uparrow$ \\
\midrule
\textbf{Ours} & \textbf{4.26} & \textbf{4.20} & \textbf{4.17} & \textbf{67.9\%} \\
K-means & 3.65 & 3.12 & 3.44 & 46.8\% \\
CRAFT & 3.60 & 3.04 & 3.41 & 46.0\% \\
MCD-SSC & 3.53 & 2.87 & 3.31 & 41.9\% \\
\bottomrule
\end{tabular*}

\end{table}

\paperheading{Automatic metrics align with human judgments.}
\looseness=-1
Across all 2,000 evaluated concepts, sign-reversed coherence distance correlates with human-rated spatial focus and semantic consistency at Spearman $\rho=0.627$ and $0.483$, respectively. Its association with spatial focus remains positive within every method ($\rho=0.223$--$0.487$). Sign-reversed corrected IoU also correlates positively with all three human dimensions in the pooled analysis ($\rho=0.341$--$0.462$), with less consistent within-method associations. Appendix~\ref{app:human_evaluation} reports additional concept-level associations and confidence intervals.

\begin{figure}[hpt!]
    \centering
    \setlength{\abovecaptionskip}{2pt}
    \setlength{\belowcaptionskip}{0pt}

    \includegraphics[width=\columnwidth]{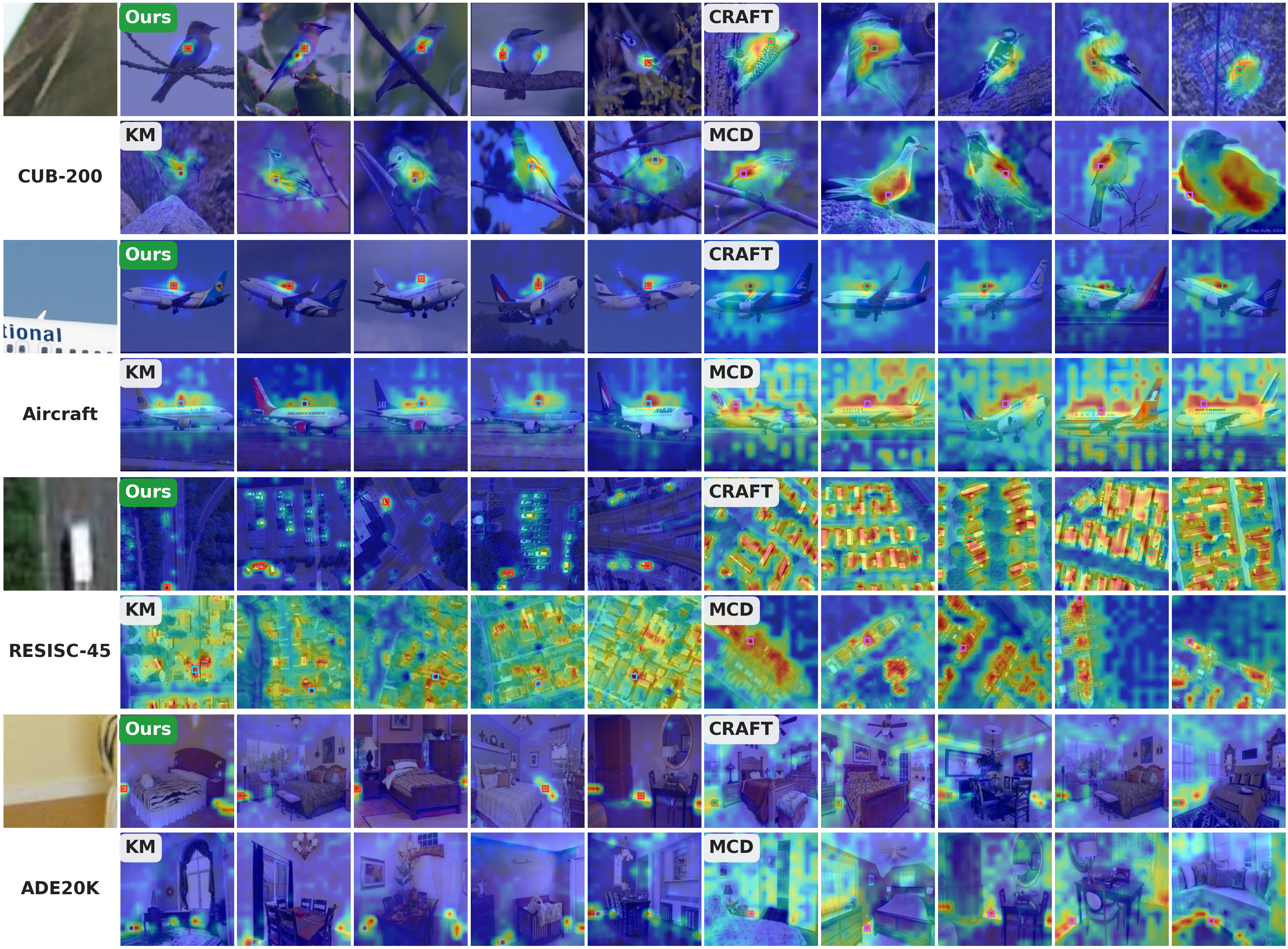}
    \caption{Qualitative comparison on CUB-200, Aircraft, RESISC-45, and ADE20K (top to bottom). Each dataset shows top-5 concept neighbors for Ours (top-left), CRAFT (top-right), K-means (bottom-left), and MCD-SSC (bottom-right).}

    \label{fig:qualitative}
\end{figure}

\paperheading{Qualitative comparison.}
Figure~\ref{fig:qualitative} pairs our prototypes with baseline concepts whose top-activating patches best align across each prototype's top-activating images. Each method shows its own top-5 neighbors as heatmap overlays. Our concepts localize specific structures (bird wing patterns, aircraft antennae, baseboard trim, and individual vehicles), while baselines activate diffusely.

\section{Conclusion}
\looseness=-1
We introduced \ourwork, a framework for discovering spatially grounded visual concepts from frozen foundation model representations without supervision. Across diverse datasets and backbones, our concepts preserve discriminative information while substantially improving coherence and distinctness over existing baselines. Our human study showed significantly higher ratings for semantic consistency, spatial focus, and interpretability, with greater agreement among raters. Our coherence and distinctness metrics also align with human judgments.

Future research could include hierarchical or compositional vocabularies, prototypes at multiple resolutions, and adapting discovered concepts to downstream tasks. Additionally, although our predictive $R^2$ score provides a label-free basis for model selection, developing selection criteria that reliably generalize across domains remains an open challenge.

Nonetheless, \ourwork{} makes the visual concepts a foundation model encodes directly inspectable, without labels or retraining, opening what these models know to human understanding.

\FloatBarrier

\section*{LLM Usage Statement}
OpenAI Codex assisted with text and related-work refinement, figure and table formatting, and generated portions of implementation code. All tool-assisted material was reviewed and approved by the authors.

{
\small
\bibliographystyle{ieeenat_fullname}
\bibliography{references}
}

\clearpage

\onecolumn

\appendix
\section{Additional RA-SAE Results}
\label{app:SAE}
RA-SAE~\cite{fel2025archetypal} is designed for an over-complete dictionary, whereas our main comparison fixes the concept budget. Table~\ref{tab:ra_sae_matched_K} reports the matched-budget comparison and Table~\ref{tab:ra_sae_overcomplete} reports a separate over-complete reference. RA-SAE is evaluated through cosine responses to its decoder atoms. These settings provide complementary comparisons rather than identical concept budgets.

At $K=500$, our method has higher spatial completeness and better coherence and distinctness than RA-SAE on all four datasets. Linear completeness favors our method on CUB-200 and Aircraft, and RA-SAE on RESISC-45 and ADE20K. The single-seed over-complete RA-SAE reference remains below our method on all reported CUB-200 metrics.

\begin{table}[hbt!]
\caption{Additional comparison with RA-SAE~\cite{fel2025archetypal}. Both methods use $K=500$ concepts; test results are mean $\pm$ standard deviation over five seeds. Boldface retains the best-overall marking from the full comparison with the main-paper baselines (Table~\ref{tab:main_results}).}
\label{tab:ra_sae_matched_K}
\centering
\resizebox{\columnwidth}{!}{
\begin{tabular}{llcccc}
\toprule
Metric & Method & CUB-200 & Aircraft & RESISC-45 & ADE20K \\
\midrule
Completeness $\uparrow$ (linear) & Ours              & $\mathbf{0.832 \pm 0.007}$ & $\mathbf{0.685 \pm 0.009}$ & $0.893 \pm 0.004$ & $0.618 \pm 0.003$ \\
 & RA-SAE                                            & $0.689 \pm 0.021$ & $0.563 \pm 0.006$ & $0.915 \pm 0.001$ & $0.624 \pm 0.003$ \\
\hline
Completeness $\uparrow$ (spatial) & Ours             & $\mathbf{0.864 \pm 0.008}$ & $\mathbf{0.740 \pm 0.008}$ & $\mathbf{0.947 \pm 0.001}$ & $0.683 \pm 0.005$ \\
 & RA-SAE                                            & $0.839 \pm 0.012$ & $0.662 \pm 0.011$ & $0.938 \pm 0.004$ & $0.682 \pm 0.003$ \\
\hline
Coherence $\uparrow$ (exact) & Ours                  & $\mathbf{0.882 \pm 0.005}$ & $\mathbf{0.891 \pm 0.002}$ & $\mathbf{0.739 \pm 0.006}$ & $\mathbf{0.738 \pm 0.003}$ \\
 & RA-SAE                                            & $0.511 \pm 0.006$ & $0.635 \pm 0.004$ & $0.413 \pm 0.005$ & $0.507 \pm 0.009$ \\
\hline
Coherence $\downarrow$ (dist) & Ours                 & $\mathbf{0.243 \pm 0.018}$ & $\mathbf{0.326 \pm 0.012}$ & $\mathbf{1.456 \pm 0.041}$ & $\mathbf{1.074 \pm 0.020}$ \\
 & RA-SAE                                            & $2.380 \pm 0.044$ & $1.249 \pm 0.030$ & $3.289 \pm 0.046$ & $2.055 \pm 0.036$ \\
\hline
Distinctness $\downarrow$ & Ours                     & $\mathbf{0.164 \pm 0.004}$ & $\mathbf{0.159 \pm 0.005}$ & $\mathbf{0.231 \pm 0.001}$ & $\mathbf{0.251 \pm 0.005}$ \\
 & RA-SAE                                            & $0.381 \pm 0.005$ & $0.382 \pm 0.003$ & $0.465 \pm 0.002$ & $0.307 \pm 0.002$ \\
\bottomrule
\end{tabular}
}

\end{table}

\begin{table}[hbt!]
\caption{CUB-200 results for RA-SAE in its native over-complete regime ($K=4096$), compared with our $K=500$ concepts. Our results summarize five seeds; RA-SAE is a single-seed comparison. The concept budgets differ.}
\label{tab:ra_sae_overcomplete}
\centering
\begin{tabular}{lcc}
\toprule
Metric & Ours ($K{=}500$) & RA-SAE ($K{=}4096$) \\
\midrule
Completeness $\uparrow$ (linear)   & $\mathbf{0.832 \pm 0.007}$ & $0.771$ \\
Completeness $\uparrow$ (spatial)  & $\mathbf{0.864 \pm 0.008}$ & $0.718$ \\
Coherence $\uparrow$ (exact)       & $\mathbf{0.882 \pm 0.005}$ & $0.490$ \\
Coherence $\downarrow$ (dist)      & $\mathbf{0.243 \pm 0.018}$ & $2.493$ \\
Distinctness $\downarrow$          & $\mathbf{0.164 \pm 0.004}$ & $0.376$ \\
\bottomrule
\end{tabular}

\end{table}

\FloatBarrier
\section{Additional Backbone Results}
\label{app:cross_backbones}
Table~\ref{tab:cross_backbones_full} extends the main-paper backbone comparison to include RA-SAE. Our method has the highest exact coherence, lowest coherence distance, and lowest non-collapsed distinctness across the four backbones.

\begin{table}[t]
\caption{Backbone robustness on CUB-200 using SigLIP2~\cite{tschannen2025siglip}, Perception Encoder (PE-1024)~\cite{bolya2026perception}, RADIO-L~\cite{heinrich2025radiov2}, and DINOv3~\cite{simeoni2025dinov3} representations. Test results are mean $\pm$ standard deviation over five seeds, with $K=500$ concepts for all methods. Best non-reference, non-collapsed result per backbone and metric is \textbf{bolded}; Global/CLS and Backbone reference probes are \textit{italicized}. RA-SAE~\cite{fel2025archetypal} follows the expanded baseline set of Table~\ref{tab:ra_sae_matched_K}. $^{\dagger}$MCD-SSC collapses under PE-1024 (linear completeness $0.104$), so its distinctness score is omitted.}
\label{tab:cross_backbones_full}
\centering
\footnotesize
\setlength{\tabcolsep}{3pt}
\begin{tabular*}{\textwidth}{@{\extracolsep{\fill}}llcccc@{}}
\toprule
Metric & Method & SigLIP2 & PE-1024 & RADIO-L & DINOv3 \\
\midrule
\multirow{6}{*}{Completeness $\uparrow$ (linear)} & Ours & $0.785 \pm 0.010$ & $\mathbf{0.777 \pm 0.007}$ & $\mathbf{0.678 \pm 0.020}$ & $\mathbf{0.760 \pm 0.004}$ \\
 & K-means & $\mathbf{0.792 \pm 0.005}$ & $0.664 \pm 0.015$ & $0.559 \pm 0.015$ & $0.685 \pm 0.006$ \\
 & CRAFT & $0.784 \pm 0.010$ & $0.774 \pm 0.009$ & $0.558 \pm 0.004$ & $0.680 \pm 0.016$ \\
 & MCD-SSC & $0.578 \pm 0.014$ & $0.104 \pm 0.006$ & $0.560 \pm 0.016$ & $0.518 \pm 0.028$ \\
 & RA-SAE & $0.785 \pm 0.012$ & $0.646 \pm 0.026$ & $0.598 \pm 0.015$ & $0.669 \pm 0.011$ \\
 & \textit{Global/CLS} & $\mathit{0.837 \pm 0.002}$ & $\mathit{0.729 \pm 0.001}$ & $\mathit{0.868 \pm 0.003}$ & $\mathit{0.911 \pm 0.001}$ \\
\midrule
\multirow{6}{*}{Completeness $\uparrow$ (spatial)} & Ours & $\mathbf{0.822 \pm 0.008}$ & $0.816 \pm 0.010$ & $0.761 \pm 0.008$ & $\mathbf{0.826 \pm 0.009}$ \\
 & K-means & $0.814 \pm 0.008$ & $0.727 \pm 0.020$ & $0.769 \pm 0.008$ & $0.807 \pm 0.012$ \\
 & CRAFT & $0.820 \pm 0.009$ & $0.823 \pm 0.009$ & $0.774 \pm 0.011$ & $0.825 \pm 0.011$ \\
 & MCD-SSC & $0.807 \pm 0.014$ & $\mathbf{0.826 \pm 0.015}$ & $\mathbf{0.787 \pm 0.015}$ & $0.796 \pm 0.010$ \\
 & RA-SAE & $0.807 \pm 0.006$ & $0.729 \pm 0.016$ & $0.764 \pm 0.006$ & $0.814 \pm 0.016$ \\
 & \textit{Backbone} & $\mathit{0.869 \pm 0.007}$ & $\mathit{0.900 \pm 0.002}$ & $\mathit{0.864 \pm 0.010}$ & $\mathit{0.892 \pm 0.005}$ \\
\midrule
\multirow{5}{*}{Coherence $\uparrow$ (exact)} & Ours & $\mathbf{0.884 \pm 0.003}$ & $\mathbf{0.862 \pm 0.004}$ & $\mathbf{0.834 \pm 0.005}$ & $\mathbf{0.886 \pm 0.003}$ \\
 & K-means & $0.627 \pm 0.003$ & $0.517 \pm 0.001$ & $0.430 \pm 0.004$ & $0.443 \pm 0.002$ \\
 & CRAFT & $0.545 \pm 0.007$ & $0.349 \pm 0.002$ & $0.370 \pm 0.006$ & $0.380 \pm 0.009$ \\
 & MCD-SSC & $0.367 \pm 0.007$ & $0.290 \pm 0.006$ & $0.288 \pm 0.004$ & $0.234 \pm 0.005$ \\
 & RA-SAE & $0.620 \pm 0.011$ & $0.488 \pm 0.005$ & $0.413 \pm 0.005$ & $0.406 \pm 0.008$ \\
\midrule
\multirow{5}{*}{Coherence $\downarrow$ (dist)} & Ours & $\mathbf{0.648 \pm 0.018}$ & $\mathbf{0.564 \pm 0.024}$ & $\mathbf{0.865 \pm 0.036}$ & $\mathbf{0.192 \pm 0.003}$ \\
 & K-means & $2.246 \pm 0.022$ & $4.191 \pm 0.065$ & $3.699 \pm 0.036$ & $1.408 \pm 0.010$ \\
 & CRAFT & $2.869 \pm 0.083$ & $5.429 \pm 0.071$ & $4.124 \pm 0.054$ & $1.759 \pm 0.029$ \\
 & MCD-SSC & $4.206 \pm 0.070$ & $7.799 \pm 0.099$ & $4.568 \pm 0.060$ & $4.095 \pm 0.072$ \\
 & RA-SAE & $2.278 \pm 0.065$ & $4.466 \pm 0.095$ & $3.764 \pm 0.116$ & $1.617 \pm 0.020$ \\
\midrule
\multirow{5}{*}{Distinctness $\downarrow$} & Ours & $\mathbf{0.178 \pm 0.002}$ & $\mathbf{0.104 \pm 0.002}$ & $\mathbf{0.182 \pm 0.005}$ & $\mathbf{0.192 \pm 0.001}$ \\
 & K-means & $0.473 \pm 0.002$ & $0.301 \pm 0.002$ & $0.476 \pm 0.001$ & $0.396 \pm 0.003$ \\
 & CRAFT & $0.484 \pm 0.002$ & $0.392 \pm 0.003$ & $0.490 \pm 0.004$ & $0.408 \pm 0.003$ \\
 & MCD-SSC & $0.560 \pm 0.002$ & $\text{--}^{\dagger}$ & $0.526 \pm 0.003$ & $0.403 \pm 0.013$ \\
 & RA-SAE & $0.455 \pm 0.007$ & $0.286 \pm 0.003$ & $0.476 \pm 0.001$ & $0.398 \pm 0.003$ \\
\bottomrule
\end{tabular*}

\end{table}

\FloatBarrier
\section{Additional Human-Evaluation Results}
\label{app:human_evaluation}
All 27 method comparisons across the three rating questions and three outcome families remain significant after a global Holm correction, with maximum adjusted $p=0.000487$. These comparisons use two-sided Wilcoxon signed-rank tests on 25 paired bundle summaries. The study was reviewed by our institutional review board and determined exempt; participants provided informed consent.

Table~\ref{tab:human_metric_validation} reports associations between automatic metrics and mean human ratings. Coherence distance and corrected IoU are sign-reversed so higher values indicate better concept quality. Human ratings use validation examples, while automatic metrics use test examples from the same checkpoints.

\begin{table}[htbp]
\caption{Pooled concept-level associations with human judgments across 2,000 CUB-200 concepts. Confidence intervals resample complete participant bundles.}
\label{tab:human_metric_validation}
\centering
\small
\setlength{\tabcolsep}{6pt}
\begin{tabular}{llc}
\toprule
Automatic metric & Human dimension & Spearman $\rho$ [95\% CI] \\
\midrule
$-$Coherence distance & Semantic consistency & $0.483\;[0.409,\,0.556]$ \\
$-$Coherence distance & Spatial focus & $0.627\;[0.552,\,0.687]$ \\
$-$Corrected IoU & Semantic consistency & $0.341\;[0.284,\,0.400]$ \\
$-$Corrected IoU & Spatial focus & $0.462\;[0.405,\,0.515]$ \\
$-$Corrected IoU & Interpretability & $0.364\;[0.311,\,0.417]$ \\
\bottomrule
\end{tabular}

\end{table}

Pooled correlations can partly reflect differences between methods. Coherence's association with spatial focus remains positive within every method: $\rho=0.223$ for \ourwork{}, $0.458$ for K-means, $0.487$ for CRAFT, and $0.426$ for MCD-SSC. Distinctness shows less consistent within-method associations.
\FloatBarrier

\FloatBarrier

\end{document}